%% file: main.tex
\pdfoutput=1
\documentclass[sigconf]{acmart}

\usepackage{algorithm}
\usepackage{algorithmic}

\newcommand{\sd}{\mathrm{sd}}
\DeclareMathOperator{\Var}{Var}

\makeatletter\define@key{Gin}{artifact}[true]{}\makeatother
\copyrightyear{2027}
\acmYear{2027}
\setcopyright{cc}
\setcctype{by}
\acmConference[WSDM 2027]{Proceedings of the Twentieth ACM International Conference on Web Search and Data Mining}{February 15--19, 2027}{Hong Kong, China.}
\acmBooktitle{Proceedings of the Twentieth ACM International Conference on Web Search and Data Mining (WSDM 2027), February 15--19, 2027, Hong Kong, China}
\acmISBN{979-8-4007-3117-4/2027/02}
\acmDOI{10.1145/3862322.3877466}
\begin{document}

\title{Optimal Spend Perturbation for Campaign Budget Allocation}

\author{Eunseok Yang}
\orcid{0009-0002-4324-3531}
\affiliation{\institution{NAVER Corporation}\city{Seongnam-si}\country{Republic of Korea}}
\email{eunseok.y@navercorp.com}

\author{Gibeom Kwon}
\orcid{0009-0006-1225-9679}
\affiliation{\institution{NAVER Corporation}\city{Seongnam-si}\country{Republic of Korea}}
\email{gibeom.kwon@navercorp.com}

\author{Kyung-Min Kim}
\orcid{0000-0003-2426-2198}
\affiliation{\institution{NAVER Corporation}\city{Seongnam-si}\country{Republic of Korea}}
\email{kyungmin.kim.ml@navercorp.com}

\begin{abstract}
An advertising budget allocator must learn how each campaign's value responds to spend as these responses drift over time. This learning requires exploration, which improves estimates of marginal returns but reduces short-term value. Existing bandit allocators set how much to explore through confidence widths or posterior spreads, which are not tied to what exploration costs or gains. We propose Optimal Spend Perturbation (OSP), which perturbs spend by zero-sum random amounts whose variances balance the immediate cost of exploration against the estimation error it reduces. Under a local loss approximation, we characterize these variances for a shared budget and show that Thompson sampling can overexplore when its prior is informative. In simulations with drifting click-response curves, OSP explores close to the amount prescribed by this analysis and consistently achieves lower regret than Thompson sampling, upper confidence bounds, and controlled variance pricing.
\end{abstract}



\maketitle

\input{sections/intro}
\input{sections/setting}
\input{sections/theory}
\input{sections/experiments}
\input{sections/conclusion}
\clearpage
\input{sections/ethics}

\bibliographystyle{ACM-Reference-Format}
\bibliography{refs}

\end{document}

%% file: sections/intro.tex
\section{Introduction}\label{sec:intro}

Online advertising is a large and growing market, with internet advertising revenue in the United States reaching \$294.6 billion in 2025~\cite{iab2026revenue}. A central problem for advertisers is how to distribute a limited daily budget across campaigns with different response curves. Campaign value, measured for example by clicks or conversions, typically increases with spend at diminishing returns. This allocation is increasingly automated with bandit algorithms that learn campaign responses from data~\cite{nuara2022online,gigli2024multiarmed,ge2024multitask}.

Because these responses are unknown and change over time~\cite{gangopadhyay2025adaptive,yang2026constrained,keskin2017chasing}, a budget allocator must learn while it allocates. Exploration improves estimates of marginal returns, that is, the value earned from an additional unit of budget. It also moves spend away from the current best allocation and reduces short-term value. When budgets barely change from day to day, the data reveal the value of the current allocation but provide little information about marginal returns. An allocator that never moves its budgets can therefore stop learning. This phenomenon is known as incomplete learning in dynamic pricing~\cite{harrison2012bayesian,keskin2014dynamic}. Moving budgets too much also wastes value, so the allocator must decide how much to explore.

Existing allocators model campaign responses with Gaussian processes~\cite{nuara2022online}, global--local and multi-task models~\cite{han2020contextual,ge2024multitask}, or parametric saturating curves~\cite{gigli2024multiarmed}. To track changes, they use sliding windows or discounting~\cite{garivier2011switching,fiandri2024sliding} or change-point detection~\cite{gangopadhyay2025adaptive}. Exploration is typically driven by Thompson sampling (TS)~\cite{gigli2024multiarmed,ge2024multitask,nuara2022online}, upper confidence bounds (UCB)~\cite{nuara2022online,gangopadhyay2025adaptive}, or a minimum-dispersion rule from dynamic pricing~\cite{denboer2014controlled}.

In these methods, the amount of exploration is controlled by a quantity that is not directly tied to what exploration costs or gains. This quantity may be the budget-grid resolution, the data-window length, the confidence width, or the minimum dispersion. Nuara et al.~\cite{nuara2022online} find that finer budget grids can reduce revenue because the algorithm must explore more arms. Den Boer and Zwart~\cite{denboer2014controlled} observe that the best value of their dispersion constant depends on the horizon and leave its choice open. Even TS explores in proportion to posterior uncertainty when further exploration has little value. More generally, the same uncertainty can justify different amounts of exploration depending on the local shape of the response curve and the information already supplied by the prior.

We propose Optimal Spend Perturbation (OSP), a budget allocator that derives how much to explore from the loss. Each day, OSP computes the best allocation under its current estimates and perturbs the campaign budgets by random amounts that sum to zero. The perturbation sizes balance their immediate cost against the estimation error they reduce. Like information-directed sampling~\cite{russo2018information} and the knowledge gradient~\cite{frazier2008knowledge}, OSP values exploration through the information it provides. Unlike these methods, OSP derives the exploration size for a shared budget from a small convex problem instead of evaluating candidate actions at every step.

\textbf{Our contributions.}
We derive the loss of a perturbation-based allocator under a shared budget and characterize, under a local loss approximation, the spend variances that minimize it (Theorem~\ref{thm:main}). We also show that TS can overexplore when its prior is informative and can incur up to twice the optimal loss in a symmetric account (Proposition~\ref{prop:ts}). In simulations with drifting response curves, OSP explores close to the prescribed amount and achieves lower regret than TS, UCB, and a minimum-dispersion rule across drift speeds and account sizes (Section~\ref{sec:exp}).

%% file: sections/setting.tex
\section{Problem Setting}\label{sec:setting}

We consider an advertiser who allocates a daily budget $B$ across $K$ campaigns. On day $t$, the allocator chooses spend $x_{k,t}\ge 0$ with $\sum_k x_{k,t}=B$, and campaign $k$ yields a value, such as clicks or conversions,
\begin{equation}\label{eq:model}
y_{k,t}=f_{k,t}(x_{k,t})+\sigma_k\varepsilon_{k,t},\qquad f_{k,t}(x)=\frac{\beta_{k,t}\,x}{x+\kappa_{k,t}},
\end{equation}
where $\varepsilon_{k,t}$ is zero-mean noise with unit variance. The response curve $f_{k,t}$ saturates at $\beta_{k,t}$ and reaches half of this level at spend $\kappa_{k,t}$. It is the Hill curve of media mix models~\cite{jin2017bayesian} with unit shape. Its parameters $\theta_{k,t}=(\log\beta_{k,t},\log\kappa_{k,t})$ drift slowly over time, and we drop the index $t$ when no confusion arises.

The optimal allocation maximizes the expected value,
\begin{equation}\label{eq:opt}
x^*_t\in\mathop{\arg\max}_{x\ge0,\ \sum_k x_k=B}\ \sum_k f_{k,t}(x_k),
\end{equation}
and equalizes the marginal returns $f'_{k,t}(x^*_{k,t})$ of the campaigns that receive budget. We measure performance by the \emph{steady-state daily regret}, the expected shortfall $\sum_k[f_{k,t}(x^*_{k,t})-f_{k,t}(x_{k,t})]$ as a percentage of the optimal value, averaged over the days after an initial period. Unlike the cumulative regret over a finite horizon, this metric suits an allocator that runs without an end date.

The allocator estimates $\theta_k$ by maximum a posteriori (MAP) estimation with prior mean $\theta_0$ and prior precision $\Lambda_0$. It discounts an observation of age $s$ by the factor $\omega^s$, so its effective memory is $L=1/(1-\omega)$ days. The certainty-equivalent (CE) allocation $\hat x_t$ solves \eqref{eq:opt} under the estimated curves. Since the CE allocation alone can stop learning, we study \emph{perturbation policies}, which spend
\begin{equation}\label{eq:policy}
x_t=\hat x_t+r_t,\qquad \textstyle\sum_k r_{k,t}=0,
\end{equation}
where $r_t$ is a zero-mean random perturbation drawn independently of the estimation error. The \emph{spend variance} $V_k=\Var(r_{k,t})$ measures how much the policy explores campaign $k$. Two curvatures determine the loss in expected value. The curvature $c_k=-f_k''(\hat x_k)$ measures how fast the marginal return of campaign $k$ falls with spend. The \emph{effective curvature} $\tilde c_k=c_k+(\sum_{j\ne k}c_j^{-1})^{-1}$ is the curvature of the loss when spend moves into campaign $k$ alone and the other campaigns absorb the change optimally.

Our analysis rests on three assumptions. (A1)~Near $x^*_t$, the loss in expected value is quadratic in the allocation error. (A2)~Information about marginal returns comes only from the perturbation $r_t$, because the moves of $\hat x_t$ that track a drifting optimum are largely confounded with the drift itself. (A2) fails without drift (Section~\ref{sec:results}). (A3)~The estimated marginal return $\hat m_k=\hat f_k'(\hat x_k)$ of campaign $k$ has precision $\pi_k=\pi_{0,k}+LV_k/\sigma_k^2$, with errors independent across campaigns. Here $\pi_{0,k}$ is the precision that the prior provides about this marginal return when the data already fix the level of the curve at $\hat x_k$ (Section~\ref{sec:osp}). Our results are first-order approximations for large $L$ and characterize optimality within perturbation policies under this information model. The simulator of Section~\ref{sec:exp} does not impose (A1)--(A3), and the experiments focus on drifting curves with priors centered at the population mean.

%% file: sections/theory.tex
\section{Optimal Spend Perturbation}\label{sec:theory}

In this section, we derive the spend variances that minimize the loss (Section~\ref{sec:thm}), turn them into the OSP allocator (Section~\ref{sec:osp}), and compare the exploration of TS and UCB with these variances (Section~\ref{sec:existing}).

\subsection{Optimal Spend Variances}\label{sec:thm}

We express the result through three campaign-level quantities,
\begin{equation}\label{eq:norm}
\bar V_k=\frac{\sigma_k}{\sqrt{c_k\tilde c_kL}},\qquad \bar\ell_k=\sqrt{\frac{c_k}{\tilde c_k}}\,\frac{\sigma_k}{\sqrt L},\qquad \eta_k=\frac{\pi_{0,k}\,\sigma_k\sqrt{c_k\tilde c_k}}{\sqrt L}.
\end{equation}
As Theorem~\ref{thm:main} shows, $\bar V_k$ is the optimal spend variance without prior information and $\bar\ell_k$ is the corresponding daily loss. The \emph{prior strength} $\eta_k$ compares the prior precision with the precision that $\bar V_k$ produces over the memory $L$. We write $v_k=V_k/\bar V_k$. The next theorem shows that the loss depends on the allocator only through the spend variances and characterizes the optimum.

\begin{theorem}\label{thm:main}
Under \textup{(A1)--(A3)}, the following hold for perturbation policies.

\textup{(a)}~The expected daily loss from estimation error and perturbation is
\begin{equation}\label{eq:loss}
J(V)=\sum_k\frac{\bar\ell_k}{2}\Big(v_k+\frac{1}{\eta_k+v_k}\Big),
\end{equation}
and a zero-sum perturbation with variances $V$ exists if and only if the polygon inequality $\sqrt{V_k}\le\sum_{j\ne k}\sqrt{V_j}$ holds for every $k$.

\textup{(b)}~The feasible set is convex and $J$ is strictly convex, so the minimizer $V^{\mathrm{opt}}$ is unique. If $\bar V_k(1-\eta_k)_+$ satisfies the inequality in \textup{(a)}, then $V_k^{\mathrm{opt}}=\bar V_k(1-\eta_k)_+$.
\end{theorem}

\begin{proof}
We prove (a) by splitting the loss into an estimation term and a perturbation term and then constructing the perturbations, and (b) by convexity. For (a), let $C=\mathrm{diag}(c)$. After re-optimization under the budget, an error $e$ in the estimated marginal returns shifts the allocation by $Me$, where
\[
M=C^{-1}-\frac{C^{-1}\mathbf{1}\mathbf{1}^\top C^{-1}}{\mathbf{1}^\top C^{-1}\mathbf{1}},
\]
and by (A1) it costs $e^\top Me/2$. Since $M_{kk}=1/\tilde c_k$ and the errors are independent across campaigns with variances $1/\pi_k$, the expected estimation loss is $\sum_k 1/(2\tilde c_k\pi_k)$. A perturbation independent of $e$ adds $\mathbb{E}[r^\top Cr]/2=\sum_k c_kV_k/2$. With (A3) and $V_k=v_k\bar V_k$,
\[
\frac{c_kV_k}{2}=\frac{\bar\ell_k v_k}{2},\qquad \frac{1}{2\tilde c_k\pi_k}=\frac{\bar\ell_k}{2(\eta_k+v_k)},
\]
which sum to \eqref{eq:loss}. The inequality is necessary, since $r_k=-\sum_{j\ne k}r_j$ and Minkowski's inequality give $\sd(r_k)\le\sum_{j\ne k}\sd(r_j)$. For sufficiency, let $s_k=\sqrt{V_k}$ with $s_1$ the largest. By the intermediate value theorem, the sum of planar vectors with lengths $s_2,\dots,s_K$ can take any length between its minimum, which is at most $\max_{k\ge2}s_k\le s_1$, and its maximum $\sum_{k\ge2}s_k\ge s_1$. Choosing a configuration whose sum has length $s_1$ and setting $d_1$ to the negative of that sum gives vectors $d_k\in\mathbb{R}^2$ with $|d_k|=s_k$ and $\sum_k d_k=0$. For $z$ uniform on $\{\pm1\}^2$, $\mathbb{E}[zz^\top]=I$, so $r_k=d_k^\top z$ has variance $V_k$ and $\sum_k r_k=0$.

For (b), the constraint reads $V_k\le\sum_{j\ne k}V_j+2\sum_{i<j;\,i,j\ne k}\sqrt{V_iV_j}$, whose right side is concave, so the feasible set is convex. Each summand $v+1/(\eta+v)$ is strictly convex with zero derivative at $v=1-\eta$, which gives the interior solution.
\end{proof}

Theorem~\ref{thm:main} shows that the optimal amount of exploration differs across campaigns and over time. By \eqref{eq:norm}, without prior information the optimal variance is larger for campaigns with noisier responses, for campaigns whose response curves are flat so that variation is cheap, and for estimators with a shorter memory. Without forgetting, $L$ grows as $t$ and $\bar V_k$ decays as $t^{-1/2}$. This is the rate at which the controlled variance pricing (CVP) of den Boer and Zwart~\cite{denboer2014controlled} shrinks its minimum dispersion, so Theorem~\ref{thm:main} can be read as choosing the per-campaign constant that they leave open. With an informative prior, exploration stops for campaigns whose prior already determines the marginal return ($\eta_k\ge1$). OSP follows these differences by recomputing the optimal variances every day (Section~\ref{sec:osp}).

Theorem~\ref{thm:main} also shows that the shared budget lowers the cost of exploration. A perturbation of all campaigns costs $\sum_k c_kV_k/2$ with the curvature $c_k$ rather than the effective curvature $\tilde c_k$, because the campaigns that absorb a change also gain information from it. An allocator that prices each perturbation as if one campaign moved alone therefore overstates the cost and explores too little.

\subsection{The OSP Allocator}\label{sec:osp}

OSP applies Theorem~\ref{thm:main} to the current estimates every day (Algorithm~\ref{alg:osp}). Lines~2--4 estimate the inputs of \eqref{eq:norm}, line~5 solves the convex problem of Theorem~\ref{thm:main}, and lines~6--7 realize the variances with a zero-sum perturbation, as in the proof. The data term of (A3) is the likelihood precision of the slope in a discounted local linear fit. In line~4, the prior precision about the marginal return is $\pi_{0,k}=q_k^\top\Lambda_0q_k/(\nabla_\theta\hat m_k^\top q_k)^2$, where $\nabla_\theta$ is the gradient with respect to $\theta_k$ and $q_k\perp\nabla_\theta\hat f_k(\hat x_{k,t})$ is the direction in which the curve keeps its level at $\hat x_{k,t}$. Line~5 returns the closed form of Theorem~\ref{thm:main}(b) when it is feasible and otherwise finds the boundary solution by bisection. In our experiments, clipping in line~7 changes the realized variances little: quadrupling the variances raises the realized ones by a median factor of 3.85 (3.87 for campaigns with low CE spend). OSP has no exploration parameter. Apart from the estimates, its inputs are the prior and the memory $L$, which belong to the estimator and are shared by all compared methods (Section~\ref{sec:setup}). The amount of exploration depends on them through $\eta_k$ and $\bar V_k$, as that of TS depends on them through its posterior.

\begin{algorithm}[t]
\caption{Optimal Spend Perturbation (OSP)}\label{alg:osp}
\begin{algorithmic}[1]
\REQUIRE daily budget $B$, prior $(\theta_0,\Lambda_0)$, forgetting factor $\omega$
\FOR{$t=1,2,\dots$}
\STATE Fit $\hat\theta_k,\hat\sigma_k$ for each $k$ by MAP, discounting age-$s$ data by $\omega^s$
\STATE $\hat x_t\gets$ solution of \eqref{eq:opt} under the fitted curves
\STATE Compute $c_k,\tilde c_k$ at $\hat x_t$ and $\pi_{0,k}$ from $\Lambda_0$; form \eqref{eq:norm}
\STATE $V\gets$ minimizer of \eqref{eq:loss} under the polygon inequality
\STATE Draw zero-sum $r_t$ with $\Var(r_{k,t})=V_k$ as in the proof
\STATE Spend $x_t\gets\hat x_t+r_t$, clipped at 0 and rescaled to sum to $B$
\STATE Observe $y_{k,t}$ for each $k$
\ENDFOR
\end{algorithmic}
\end{algorithm}

\subsection{Comparison with TS and UCB}\label{sec:existing}

When the posterior is parametric and forgets at the rate of the estimator, a posterior draw perturbs the estimated marginal returns by an independent error with variance $1/\pi_k$. TS is therefore a perturbation policy with $V_{\mathrm{TS},k}=(M\,\mathrm{diag}(\pi)^{-1}M)_{kk}$, where $M$ maps errors in the estimated marginal returns to shifts in the CE allocation (proof of Theorem~\ref{thm:main}).

\begin{proposition}\label{prop:ts}
In a symmetric account (equal $c_k$, $\sigma_k$, and $\pi_{0,k}$), the normalized spend variance $v$ of TS is the positive root of $v^2+\eta v-1=0$, which exceeds $(1-\eta)_+$ for every $\eta>0$. Its loss ratio $J_{\mathrm{TS}}/J(V^{\mathrm{opt}})$ equals one at $\eta=0$, increases in $\eta$, and tends to two as $\eta\to\infty$.
\end{proposition}

\begin{proof}
Symmetry gives $M=(I-\mathbf{1}\mathbf{1}^\top/K)/c$, so $V_{\mathrm{TS}}=(1-1/K)/(c^2\pi)=1/(c\tilde c\pi)$, which by \eqref{eq:norm} and (A3) reads $v=1/(\eta+v)$. At $v=1-\eta$ the quadratic equals $-\eta<0$, so the positive root exceeds $1-\eta$. Since $1/(\eta+v)=v$ at the root, \eqref{eq:loss} gives $J_{\mathrm{TS}}=\bar\ell v$, while $J(V^{\mathrm{opt}})$ equals $\bar\ell(2-\eta)/2$ for $\eta<1$ and $\bar\ell/(2\eta)$ otherwise. The ratio is thus $(\sqrt{\eta^2+4}-\eta)/(2-\eta)$ for $\eta<1$, whose derivative has the sign of $(2-\eta)\eta/\sqrt{\eta^2+4}+\sqrt{\eta^2+4}-2\ge0$, and $4\eta/(\sqrt{\eta^2+4}+\eta)$ for $\eta\ge1$, which increases to two.
\end{proof}

Proposition~\ref{prop:ts} explains both the strength of TS and the gap that OSP closes. The posterior spread of TS shrinks at the rate at which information accrues, so its exploration scales automatically with $\sigma_k$, $c_k$, $\tilde c_k$, and $L$. However, a posterior draw adds a perturbation that costs as much as the estimation error, even when the prior already determines the marginal return. TS in the symmetric account therefore incurs up to twice the optimal loss, which is the familiar gap between the risk of a posterior draw and that of the posterior mean. With an informative prior, this gap can exceed the value of exploration itself. In the symmetric account, greedy ($v=0$) has loss $\bar\ell/(2\eta)$ by \eqref{eq:loss}, and $J_{\mathrm{TS}}=\bar\ell v$ exceeds it exactly when $\eta>1/\sqrt2$, so TS then loses even to greedy.

TS explores close to the optimum only under three conditions, namely that the posterior draws a whole parametric curve, that its memory matches the drift, and that the prior is weak. The TS allocators cited here each violate at least one of them, by sampling grid points independently~\cite{nuara2022online,ge2024multitask}, fixing the memory~\cite{fiandri2024sliding,gangopadhyay2025adaptive}, or not forgetting~\cite{gigli2024multiarmed}. The TS in Section~\ref{sec:exp} therefore draws a whole parametric curve and forgets at the rate of the estimator.

UCB is not a perturbation policy, because it shifts spend deterministically toward the levels where its curves are most uncertain. The shift scales with the square root of the confidence width $b_t$ of Nuara et al.~\cite{nuara2022online}, which grows as $\log t$ regardless of $\sigma_k$, $c_k$, and $L$, so UCB explores more the longer it runs.

%% file: sections/experiments.tex
\section{Experiments}\label{sec:exp}

\subsection{Setup}\label{sec:setup}

\paragraph{Simulator.} We simulate advertising accounts with $K\in\{3,5\}$ campaigns. Their click-response curves \eqref{eq:model} are drawn from a wide population, and the daily budget $B=K$ keeps most campaigns below half of their saturation level. The curves drift as AR(1) processes with a time scale of 180 days (slow drift) or 60 days (fast drift). The saturation level and the half-saturation spend wander by about 20\% and 30\% around campaign-specific means. Each account starts from a misallocated budget, with each campaign's spend off from the optimum by a factor of about two. The estimator is initialized with four weeks of history in which spend varies by only about 10\% from day to day. The standard deviation of the daily click noise is 17\% of the expected clicks in every campaign or varies from 8\% to 35\% across campaigns. In both cases, 30\% of the noise variance is common to the account. The prior is either a wide prior centered at the population mean of $\theta$ or the population distribution itself. Crossing the two drift speeds, the two values of $K$, the two noise structures, and the two priors gives 16 settings of 320 accounts each.

\paragraph{Methods.} We compare OSP with greedy, which always plays the CE allocation, and with the three exploration rules of Section~\ref{sec:intro}. TS allocates on a curve drawn from the posterior~\cite{gigli2024multiarmed}, and UCB allocates on optimistic curves with the confidence width of Nuara et al.~\cite{nuara2022online}. CVP~\cite{denboer2014controlled} keeps the sample variance of each campaign's log spend above $c_0t^{-1/2}$, with $c_0\in\{0.01,0.03,0.1\}$. These baselines use the estimator of OSP, so they differ from it only in how they explore. Two ablations modify OSP. OSP-common gives all campaigns the same log-spend variance $c_0$, and OSP-no-prior sets $\pi_{0,k}=0$. We run TS without scaling its posterior and CVP with each of its three constants. For UCB, we scale the confidence width by a factor chosen from $\{0,0.25,0.5,1\}$ on the separate seeds used to choose $L$ below, which selects 0.25. For OSP-common, the same seeds select $c_0=0.02$ from $\{0.003,0.01,0.02,0.03,0.05,0.1,0.3\}$. We run OSP as derived, without scaling its variances.

\paragraph{Metric.} We report the steady-state daily regret over days 91--360 of a 360-day run, with paired 95\% confidence intervals from common random numbers across methods. The memory $L$ of the shared estimator is the value that minimizes the regret of greedy on separate seeds (5 to 15 days, depending on the setting), a choice made for the baseline rather than for OSP.

\subsection{Results}\label{sec:results}

\begin{table}[t]
\caption{Steady-state regret (\% of optimal clicks, averaged over priors and noise structures) and measured exploration $u$. CVP uses $c_0=0.1$ (the other constants are within 0.01 points). Bold marks the lowest regret outside the ablations. The paired 95\% CI of each baseline's difference from OSP in a column has a half-width of at most 0.07 points.}\label{tab:main}
\input{tables/table1}
\end{table}

OSP has the lowest regret of all baselines in every column of Table~\ref{tab:main}. Its regret is 19--35\% lower than that of TS across the 16 settings, with larger gaps under fast drift, and 2--7\% lower than that of UCB in each column. The gap to TS is 21--35\% under the wide prior and 19--27\% under the population prior, whose longer selected memory lowers $\eta_k$. Tempered TS scales the deviation of the TS draw by a factor chosen as for UCB, which selects 0.25. It explores less than OSP, and OSP's regret is still 2--5\% lower in each column. CVP coincides with greedy, because its required dispersion decays with time and is already met by the moves that track the drift, which carry no information under (A2).

The last column of Table~\ref{tab:main} explains these differences. It reports $u$, the realized spend variance relative to the optimum of Theorem~\ref{thm:main} under the true curves (median over campaigns and settings). OSP explores close to the derived optimum, whereas UCB explores three times and TS five times as much, and greedy and CVP never move spend away from the CE allocation. Regret grows with this excess. Greedy is thus a strong baseline here, because, with an informative prior, exploration is worth little (Section~\ref{sec:existing}), and TS loses to it by exploring too much. OSP-no-prior, which drops the prior term, explores about as much as TS, and OSP has 33--50\% lower regret than it. Since the analysis is a first-order approximation and $L$ is only 5 to 15 days here, we also check the prescribed amount directly. Scaling the variances of OSP by a factor confirms that its own amount of exploration is close to the best. Halving them changes the regret by at most 0.03 points, whereas quartering them raises it significantly in 14 of the 16 settings and doubling or quadrupling them in all 16.

OSP-common shows what tuning would require. In Table~\ref{tab:main}, the selected constant has lower regret than OSP under slow drift and higher regret under fast drift, by at most 0.04 points. It explores about as much as OSP ($u=0.8$), so OSP's gain here lies in setting the overall amount without tuning rather than in varying it across campaigns.

Outside the drifting environments with centered priors that we study, two things change. Without drift, the moves toward the CE allocation are informative, so (A2) fails and TS attains lower regret than OSP, by up to 0.12 points. Greedy then has higher regret than both, in line with the stationary experiments of Nuara et al.~\cite{nuara2022online}, where a greedy allocator can get stuck at suboptimal solutions. With a badly misplaced prior center, greedy has up to 0.18 points lower regret than OSP, and the loss appears to come mainly from estimation bias rather than from the amount of exploration, in line with analyses of Bayesian policies under misspecified priors~\cite{simchowitz2021bayesian}.

%% file: tables/table1.tex
\begin{tabular}{@{}lccccc@{}}
\toprule
& \multicolumn{2}{c}{Slow drift} & \multicolumn{2}{c}{Fast drift} & \\
\cmidrule(lr){2-3}\cmidrule(lr){4-5}
Method & $K=3$ & $K=5$ & $K=3$ & $K=5$ & $u$ \\
\midrule
Greedy & 2.61 & 3.09 & 3.05 & 3.64 & 0.0 \\
TS & 2.99 & 3.40 & 4.23 & 4.83 & 5.3 \\
Tempered TS & 2.43 & 2.80 & 3.00 & 3.52 & 0.6 \\
UCB & 2.41 & 2.86 & 3.00 & 3.57 & 3.1 \\
CVP & 2.61 & 3.08 & 3.05 & 3.64 & 0.0 \\
\midrule
\textbf{OSP} & \textbf{2.34} & \textbf{2.67} & \textbf{2.94} & \textbf{3.45} & 1.0 \\
\midrule
OSP-common & 2.33 & 2.65 & 2.97 & 3.49 & 0.8 \\
OSP-no-prior & 3.77 & 4.14 & 5.45 & 5.80 & 6.6 \\
\bottomrule
\end{tabular}

%% file: sections/conclusion.tex
\section{Conclusion}

We studied how much a budget allocator should explore when campaign responses drift over time. Under a shared budget and a local loss approximation, the trade-off between exploration cost and estimation error becomes a convex function of spend variances. OSP minimizes this loss each day. The same analysis explains why Thompson sampling can overexplore when the prior is informative. In simulations with drifting response curves, OSP explores close to the derived optimum and achieves lower regret than TS, UCB, and a minimum-dispersion rule. Extending the analysis beyond the local approximation, crediting the information in CE moves under slow drift, and validating OSP on response curves outside the fitted family and on real advertising data with more campaigns remain for future work.

%% file: sections/ethics.tex
\section*{Ethical Considerations}

Generative AI tools were used to help write simulation code and edit text; the authors checked all content and take responsibility for it.